\documentclass{trbunofficial}

\usepackage{booktabs}
\usepackage{array}
\usepackage{silence}
\usepackage{microtype}
\usepackage{tikz}
\usetikzlibrary{arrows.meta,fit,positioning}

\usepackage[
  authordate,
  backend=biber,
  natbib=true,
  giveninits=false,
  doi=onlynd,
  isbn=false
]{biblatex-chicago}
\newcommand{\loft}{LOFT-Sim}
\newcommand{\osm}{OpenStreetMap}
\newcommand{\josm}{JOSM}

\AtBeginDocument{\renewcommand{\cite}{\citep}}

\titleformat{\section}{\bfseries}{\thesection.}{0.4em}{\MakeUppercase}
\titlespacing*{\section}{0pt}{12pt}{*0}
\titleformat{\subsection}{\bfseries}{\thesubsection}{0.4em}{}
\titlespacing*{\subsection}{0pt}{12pt}{*0}
\titleformat{\subsubsection}{\itshape}{\thesubsubsection}{0.4em}{}
\titlespacing*{\subsubsection}{0pt}{12pt}{*0}

\setlist{topsep=3pt, itemsep=2pt, parsep=0pt}
\makeatletter
\renewpagestyle{main}{\sethead{\@AuthorHeaders}{}{}\setfoot{}{\thepage}{}}
\newpagestyle{trbtitle}{\sethead{}{}{}\setfoot{}{\thepage}{}}
\makeatother
\begin{document}

\title{\loft: A Fast-Time Traffic Simulator for Aggregate-Based Urban Air Mobility Operations over Structured Airspace}

\TRBauthor{Xingyi He}{%
  Department of Civil and Environmental Engineering, University of Michigan}{%
  hexingyi@umich.edu}[2350 Hayward Street, Ann Arbor, MI 48109][0009-0001-0938-6152]

\TRBauthor{Xingmin Wang, Ph.D.}{%
  Department of Civil and Environmental Engineering, University of Michigan}{%
  xingminw@umich.edu}[2350 Hayward Street, Ann Arbor, MI 48109][0000-0003-0435-2786]

\TRBauthor{Zihao Wang}{%
  Department of Civil and Environmental Engineering, University of Michigan}{%
  zihaooo@umich.edu}[2350 Hayward Street, Ann Arbor, MI 48109][0000-0002-5497-6100]

\TRBauthor{Zhongwei Zhao}{%
  Department of Electrical Engineering and Computer Science,  University of Michigan}{%
  markzzw@umich.edu}[1301 Beal Avenue, Ann Arbor, MI 48109][0009-0005-6746-7013]

\TRBauthor{Max Z. Li}{%
  {Department of Aerospace Engineering, Department of Civil and Environmental Engineering, Department of Industrial and Operations Engineering}, University of Michigan}{%
  maxzli@umich.edu}[1320 Beal Ave, Ann Arbor, MI 48109][0000-0001-8969-6259]

\TRBauthor*{Henry X. Liu, Ph.D.}{%
  Department of Civil and Environmental Engineering, University of Michigan\\
  University of Michigan Transportation Research Institute}{%
  henryliu@umich.edu}[2350 Hayward Street, Ann Arbor, MI 48109][0000-0002-3685-9920]

\AuthorHeaders{He, Wang, Wang, Zhao, Li, and Liu}

\maketitle

\section*{Abstract}
\vspace{5mm}

\noindent\textbf{Objectives}:~Urban air mobility (UAM) is emerging in cities, with early deployments operating repeated routes. As UAM grows from isolated flights into dense, high-tempo services, the prevailing trajectory-based operating model---which provides operational safety by coordinating each individual flight---faces a scalability challenge: coordination workload grows with every additional operation. An emerging aggregate-based alternative shifts the management burden onto shared airspace resources, but simulation tools designed around this operating concept remain lacking. This paper presents \loft{}, an open-source fast-time simulator designed for aggregate-based UAM operations over structured airspace.

\hfill\break%
\noindent\textbf{Methods}:~\looseness=-1 \loft{} represents the airspace as a digital network of operational objects covering both the airspace resources that carry traffic and the services that support operations, with a map-based toolchain for network creation and validation. A two-layer simulation core couples a network operation layer, which monitors and manages airspace elements under configurable operating policies, with a vehicle execution layer that realizes per-flight inputs as vehicle motion. A case study on a corridor network over Ann Arbor compares trajectory-based 4-D reservation with aggregate-based demand-capacity balancing (DCB).

\hfill\break%
\noindent\textbf{Findings}:~Under the tested nominal conditions, trajectory-based 4-D reservation provided robust safety assurance---pre-departure deconfliction secured the widest spacing margins---but the computation cost of its optimized variant was orders of magnitude higher and grew with traffic. Aggregate-based DCB delivered the expected efficiency and low computation cost, and with a simple flow-spreading heuristic it also achieved good safety performance. Aggregate-based management therefore shows great potential for addressing the scalability challenge while maintaining good safety and efficiency.

\hfill\break%
\noindent\textbf{Novelty}:~Shared airspace resources become managed simulation objects with monitored states and policy interfaces, so aggregate-based and trajectory-based operating concepts can be compared in one environment under common scenario assumptions.

\hfill\break%
\noindent\textbf{Practical Applications}:~\looseness=-1 \loft{} offers a common fast-time testbed on which airspace designs and operating policies can be created, simulated, and compared before candidate UAM operating concepts move to field deployment.
\clearpage

\newpage

\section{Introduction}
\label{sec:introduction}

Urban air mobility (UAM) is a subset of advanced air mobility focused on passenger- and cargo-carrying air transportation operations in and around urban or metropolitan areas \cite{faa2023,thipphavong2018}. 
Early commercial deployments show this operating model beginning to move beyond demonstrations: UPS operates medical-drone routes among Atrium Health facilities in North Carolina \cite{wakeforest2020drone}, and Meituan's drone-delivery network flies repeated daily routes over Shenzhen \cite{meituan2023}.
As services move from isolated flights toward repeated operations, a new bottleneck emerges beyond individual-flight feasibility: how UAM operations can be scheduled, coordinated, and assessed as a system.

The need to coordinate an increasing number of UAM operations presents a scalability challenge. In conventional air traffic management, air traffic control (ATC) keeps individual flights separated through clearances, vectoring, altitude assignments, and other tactical instructions, while traffic flow management acts at larger resource scales such as airports and sectors \cite{nolan2011,kuchar2000,icao2005}. Because safety assurance is mainly organized around separating individual flights, we refer to this operating model as \textit{trajectory-based}.
UAM is expected to operate in more constrained urban airspace while supporting increasingly on-demand, dense, and high-tempo service patterns \cite{faa2023,thipphavong2018,vascik2018constraints}. Under these conditions, the separation workload grows with each additional concurrent flight, making it difficult to extend a trajectory-based operating model directly to such operations.

An emerging alternative is to treat local airspace resources rather than individual flights as the primary objects of management.
The FAA UAM ConOps points in this direction through its \textit{Cooperative Areas} concept (e.g., UAM Corridors): within these structures, UAM operations may proceed without traditional ATC separation services---participants separate cooperatively through shared operational intent and procedural rules---while flow management functions, including demand-capacity balancing, are provided through cooperative services governed by FAA-approved Cooperative Operating Practices \cite{faa2023}.
We use the term \textit{aggregate-based} in this paper to describe this operating model in which the main management burden is placed on shared airspace resources rather than on pairwise deconfliction of individual 4-D trajectories.
Under this approach, the shared airspace resources, such as corridors, vertiports and their approach/departure paths, and crossing and merging points, become \textit{airspace elements}: local operational units that carry capacity, demand, access, priority, and availability states.
Management functions regulate the traffic flow entering each element and the element's operating state, while vehicles execute local spacing and conformance rules on the element they occupy. For example, a corridor may define in-trail spacing or following rules, and a crossing or merging point defines sequencing and access rules.

This aggregate-based view of operations sets the requirements for a simulator. The simulator should represent airspace elements, define the local operating rules, monitor their states during simulation, and expose interfaces through which operational policies can manage capacity, demand, access, priority, availability, and traffic flow. It should also simulate the vehicles executing through those airspace elements, following the local operating rules of the airspace element they occupy while responding to vehicle performance limits, traffic awareness, derived infrastructure-support conditions, and environmental conditions.
This paper presents \loft{} (\textbf{LO}w-altitude \textbf{F}ast-time \textbf{T}raffic \textbf{Sim}ulator)\footnote{Openly available at \url{https://github.com/michigan-traffic-lab/LOFT-Sim}.}, an open-source simulator designed for aggregate-based UAM operations over structured airspace, with this two-layer design: a network operation layer that manages airspace elements as simulation objects with monitored states and policy interfaces, and a vehicle execution layer that turns assignments and local operating rules into realized vehicle motion in fast time.
This design allows candidate operational policies to be tested and compared under common network and scenario assumptions.

Around this simulation core, \loft{} supplies the workflow that such operation studies need. A digital airspace representation captures operational objects, their relationships, and their attributes in a geographically anchored form that can be examined and reused across studies. A map-based design toolchain makes this representation practical to construct through study-area definition, creation of airspace elements and support services, geometry smoothing, and validation and diagnostics. Finally, a case study demonstrates this end-to-end workflow of airspace network design, simulation, and batch evaluation: it compares trajectory-based 4-D volume reservations with aggregate-based demand-capacity balancing on an airspace network spanning U-M's North and Medical Center campuses in Ann Arbor, quantifying the delay, computation, and separation-margin trade between the two operation-management concepts. Together, these components can support airspace design and operations studies before concepts move to field testing.

\section{Background and Related Work}
\label{sec:background}

This section situates \loft{} within two bodies of related work. We first compare UAM concepts of operations to locate aggregate-based management among existing operating concepts. We then review existing simulators to show why this operating approach still lacks evaluation tools.

\subsection{UAM Concepts of Operations}

Existing concepts of operations can be compared by three operational properties. \emph{System management focus} identifies the primary object around which system-side management organizes its decisions: an individual flight and its trajectory, an airspace element, or---at the weakest level---only airspace-wide constraints such as geofences and capacity advisories, as in Free Flight and Full Mix concepts \cite{rtca1995freeflight,hoekstra2002freeflight,sunil2015metropolis}.
The distinction is not whether a system processes individual operational intents; aggregate-based management still does. Rather, the distinction is the primary management criterion: pairwise 4-D intent/trajectory deconfliction versus resource-mediated admission, metering, and demand-capacity balancing.
\emph{Deconfliction responsibility} identifies who deconflicts individual flights pairwise, whether pre-departure or in real time: system-side services, the operators themselves, or a division between the two. 
\emph{System management function} describes what system-side management does in operation. 
Table~\ref{tab:operating-concepts} summarizes representative concepts along these three properties.

\begin{table*}[!t]
  \centering
  \caption{Representative UAM-related operating concepts}
  \label{tab:operating-concepts}
  \footnotesize
  \setlength{\tabcolsep}{2pt}
  \renewcommand{\arraystretch}{1.10}
  \begin{tabular}{@{}>{\raggedright\arraybackslash}p{0.205\textwidth}
                  >{\raggedright\arraybackslash}p{0.170\textwidth}
                  >{\raggedright\arraybackslash}p{0.220\textwidth}
                  >{\raggedright\arraybackslash}p{0.379\textwidth}@{}}
    \toprule
    Concept & System Management Focus & Deconfliction Responsibility & System Management Function \\
    \midrule
    Current ATC-managed operations
      & Trajectory-based
      & System-side (ATC separation)
      & Per-flight clearances and vectoring; flow management over airports, routes, and sectors. \\
    Trajectory-based ATM operations
      & Trajectory-based
      & System-side (ATC separation)
      & Negotiated, continuously updated per-flight 4-D reference trajectories. \\
    UTM strategic deconfliction
      & Trajectory-based
      & System-side pre-departure intent~deconfliction; operator-side~tactical
      & Pre-departure deconfliction of per-flight 4-D intent volumes among federated service suppliers. \\
    EU U-space flight authorization
      & Trajectory-based
      & System-side pre-departure~authorization; operator-side~tactical
      & Per-flight authorization checked in space and time against other authorized flights; network identification, geo-awareness, and traffic information. \\
    Free Flight and Full Mix concepts
      & Constraint-level
      & Operator-side (self-separation)
      & Capacity monitoring, advisories, and geofences; no per-flight or per-element control. \\
    FAA UAM cooperative practices
      & Aggregate-based
      & Operator-side (cooperative)
      & Access and performance requirements, demand-capacity balancing, usage equity, and cooperative flow within cooperative areas. \\
    \bottomrule
  \end{tabular}
\end{table*}

\looseness=-1 The trajectory-based concepts in Table~\ref{tab:operating-concepts}---current ATC-managed operations \cite{nolan2011,icao2005}, trajectory-based ATM operations \cite{icao2005}, UTM strategic deconfliction \cite{faautm2020,astm2022f3548}, and U-space flight authorization \cite{eu2021uspace}---keep the individual flight, trajectory, or operational intent as the unit of coordination. They may use structured airspace descriptions or four-dimensional volumes, but coordination effort still grows with the number of individual operations, and how far this per-operation coordination can extend to dense, high-tempo urban traffic remains an open question.

Aggregate-based concepts shift part of the management burden to shared airspace resources.
The FAA UAM ConOps embodies this direction through Cooperative Areas, including UAM Corridors \cite{faa2023}. In this concept, UAM Operational Intents are supported, evaluated, and coordinated through Providers of Services for UAM (PSUs) and a federated service network. At the strategic and flow-management levels, shared information about confirmed intents, corridor and vertiport resource availability, constraints, and collective demand supports demand-capacity balancing and equitable access to shared resources. 
Within the Cooperative Area, participating operators are responsible for maintaining conformance and executing local spacing and tactical conflict-management practices under FAA-approved Cooperative Operating Practices.

Recent studies also point in the same direction. NASA's X4 simulations evaluated demand-capacity balancing and sequencing/scheduling services around capacity-constrained UAM resources, including vertiports and merging or crossing waypoints \cite{lee2022dcb,moolchandani2022x4}, and joint DLR--NASA work compared slot-based, trajectory-based, and corridor-based airspace-management concepts as distinct system designs \cite{abdellaoui2025comparison}. Academic airspace-design studies go one level lower, defining elements such as air cubes, lanes, intersections, and vertiport gates with simplified local operating rules \cite{bauranov2021,dai2021airmatrix,he2022route}.

Aggregate-based management is still an emerging direction with many open questions: which airspace elements a structured network needs in the first place, how the local operating rules of each element type should be defined, and how demand-capacity balancing should be performed over shared elements so that operations scale \cite{bauranov2021,verma2022corridors,lee2022dcb,tang2025dcm}.
\loft{} is built to support studies of these questions: airspace elements become monitored simulation objects with states, local operating rules, and policy interfaces, while vehicles execute through those elements under operator-side spacing, sensing, and performance constraints.
At the same time, the simulator can also support trajectory-based operations: the operating policies can plan individual flights---for example, deconflicting 4-D trajectories before departure---instead of managing element states, so both approaches can be evaluated in the same environment.

\subsection{Existing Simulators}

UAM operations over structured airspace expose simulator needs that existing tools only partially address. AirSim, Gazebo, Isaac Sim, and CARLA-Air are robotics-level simulators that support vehicle-level and embodied-agent simulation for dynamics, perception, control, and air-ground interaction studies \cite{shah2017,gazebo2026,isaacsim2026,carlaair2026}. They are not designed for network-level demand, routing, capacity, and shared-resource evaluation, and scaling them to many interacting UAM flights can be computationally expensive.
Simulation tools for other operation stages, such as vertiport operations and multimodal transport, are also emerging: SimUAM couples ground and air microsimulation for multimodal impact analysis \cite{yedavalli2022simuam}, VertiSim models vertiport-level passenger, aircraft, and energy flows \cite{onat2024vertisim}, and MATSim-UAM studies UAM demand and infrastructure within an agent-based transport model \cite{rothfeld2018matsim}. These tools evaluate demand, infrastructure, and fleet questions rather than the operation of airspace elements themselves.
Closest to our scope are the airspace-operation simulators. BlueSky is a mature open-source simulator for air traffic management and air traffic flow research \cite{hoekstra2016}, but it is not UAM-native: structured airspace elements such as corridors are not built-in simulation objects. Early UAM studies such as Metropolis realized structured urban-airspace concepts on BlueSky through scenario scripts and study-specific extensions \cite{sunil2015metropolis}; this adaptation must be repeated for each study, and the resulting structure is difficult to reuse.
NASA's Fe3 is the closest domain comparator: a fast-time Monte Carlo environment centered on trajectory generation and collision avoidance, with models for communication and sensing, wind, traffic rules, and scheduling \cite{xue2018}. This design is well suited to trajectory-based operations but does not treat structured airspace resources as explicit, policy-managed simulation objects.
These closest simulators are thus designed around trajectory-based operations: they can be adapted to aggregate-based operation, but the adaptation is neither direct nor intuitive, because structured airspace resources---rather than individual trajectories---are the objects being managed. There is still no open-source, fast-time simulator designed for aggregate-based UAM operations over structured airspace. \loft{} fills this gap by making airspace elements editable, reusable, monitored, and managed simulation resources, while still supporting trajectory-based policies.

\section{\loft{} Overview}
\label{sec:overview}

\begin{figure}[t]
  \centering
  \includegraphics[width=0.9\columnwidth]{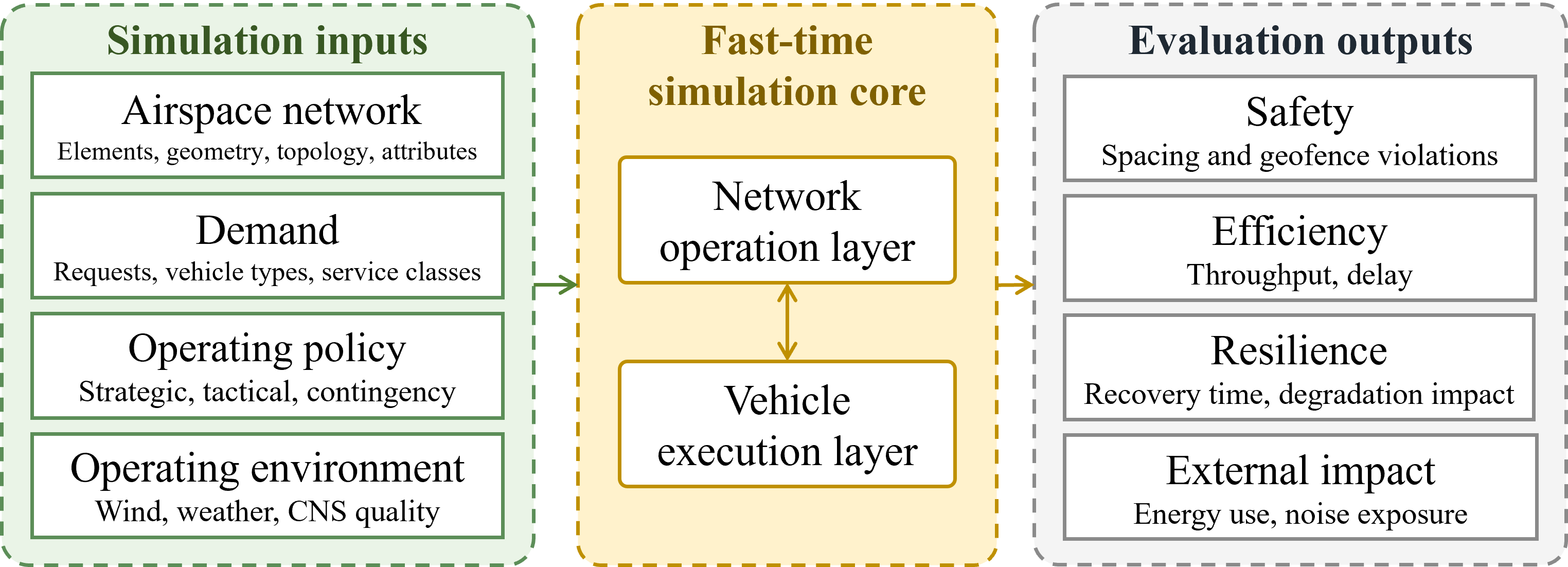}
  \caption{Overall framework of \loft{}.}
  \label{fig:overall-framework}
\end{figure}

\looseness=-1 The preceding review points to one requirement: to support aggregate-based operations, a simulator must treat shared airspace resources as objects it can manage---created, monitored, and controlled by operating policies---rather than as a fixed background for individually planned flights. \loft{} is designed around this requirement: it carries an airspace design into fast-time experiments, applies alternative operating policies, and compares the outcomes under common scenarios. Fig.~\ref{fig:overall-framework} summarizes this input--simulation--evaluation workflow.

\looseness=-1 The workflow is centered on two linked components: the digital airspace network and the fast-time simulation core. The left box groups four inputs that are bound into a scenario. The \emph{airspace network} represents operational objects through their geospatial geometry, attributes, and explicit relationships. It includes two categories of objects: \emph{airspace resources}, the navigable elements that traffic operates on; and \emph{support services}, such as the CNS infrastructure, contingency landing sites, and other facilities that assist operations. \loft{} couples this representation to a map-based workflow for defining the study area, creating the airspace elements and support services, smoothing the network geometry, and validating and diagnosing the resulting specification. The specification is geographically anchored, editable, and reusable across controlled studies. The remaining inputs specify flight requests, vehicle types, and service classes through the \emph{demand} set; the strategic, tactical, and contingency modules to be evaluated through the \emph{operating-policy} collection; and time- and location-dependent exogenous conditions and disturbances through the \emph{operating environment}. 

These inputs configure the middle-box core, which couples two layers: a \emph{network operation layer}, which monitors and manages element states and translates policy decisions into per-flight inputs; and a \emph{vehicle execution layer}, which realizes those inputs as motion under local operating rules, traffic awareness, derived local support conditions, environmental conditions, and vehicle-performance limits. Reported vehicle states feed back into element-state monitoring, closing the loop between management decisions and realized operations. The resulting element- and vehicle-level histories support study-specific measures in the four evaluation dimensions shown in the right box, 
including safety, efficiency, resilience and external impact.

\looseness=-1 The remainder of this paper is organized as follows. Section~\ref{sec:network-representation} presents the digital airspace network representation, and Section~\ref{sec:toolchain} describes its design workflow. Section~\ref{sec:implementation} details the two-layer fast-time simulation core. Section~\ref{sec:ops-mode-study} demonstrates the workflow through a controlled comparison of trajectory-based 4-D volume reservation and aggregate-based demand-capacity balancing. Section~\ref{sec:conclusion} concludes the paper.

\section{Digital Airspace Network Representation}
\label{sec:network-representation}

\looseness=-1 A central design choice in this work is to represent UAM operations over structured airspace through a digital network rather than to construct scenarios from manually scripted trajectories. Shared digital descriptions of operational objects are established practice in aviation: AIXM encodes aerodromes, airspace structures, routes, navigation aids, services, and flying restrictions as standardized features that planning and management tools reference in common \cite{aixm2026}. Existing UAM studies also use network abstractions, but these are commonly tailored to a particular optimization, scheduling problem, or case study \cite{verma2022corridors,he2022route,lee2022dcb,wei2024closures}. Such studies therefore need a representation that can be reused across studies, edited, and checked; that is anchored to real-world geography; and that describes not only the airspace through which vehicles move, but also the operational facilities, services, constraints, and procedures that affect how that airspace is used.

The digital airspace network is an extensible collection of operational objects: each object declares an object type and carries a stable identifier, a geospatial geometry, and a type-specific set of attributes. The objects fall into two families---\emph{airspace resources} and \emph{support services}---described below.

\emph{Airspace resources} are the airspace elements that vehicles operate on. Representative types follow the structures recurring in UAM airspace-design studies \cite{bauranov2021}: corridors, vertiports with their approach and departure paths, crossing or merging points, holding areas, altitude layers, and cells or blocks. Each resource is described by three kinds of information: \emph{geometry}, such as a corridor centerline or the shape and altitude range of a layer or cell; \emph{attributes}, such as capacity, access and priority rules, vehicle eligibility, and speed or maneuver limits; and \emph{topology}, the explicit relationships that record how elements connect into a navigable network---which corridors join at which points, and which approach and departure paths serve which vertiport. In the simulator, these are the resources that flights are routed through and that the network operation layer in the simulator monitors and manages.

\looseness=-1 \emph{Support services} are the objects that support flight operations without carrying traffic themselves. Representative types include communication, navigation, and surveillance (CNS) devices---such as communication relays, GNSS-augmentation stations, and surveillance sensors; contingency landing sites; and other service facilities such as vehicle charging stations. Their object model differs in all three parts. Geometry is service-specific and sometimes absent: a CNS device may need only a placement point, a wide-area service may need none, and a contingency landing site records its usable area and pad locations. Attributes describe the offered service, such as service or protocol type, nominal influence range, reference signal or accuracy parameters, capacity and eligibility, and baseline availability. Topology is absent, because support services do not form a navigable structure; instead, their operational effects are derived at simulation time by type-specific infrastructure models. A support model interprets the devices at a queried position and time and produces local service conditions, which vehicle and network modules then map to effects such as communication latency and packet loss, navigation measurement uncertainty, and surveillance detection probability and track latency. 

\section{Airspace Network and Operational-Object Design Toolchain}
\label{sec:toolchain}

To make the representation in Section~\ref{sec:network-representation} practical to construct and inspect, \loft{} provides a dedicated airspace-network editor built from \josm{}, an established \osm{} editing environment \cite{osm2026,josm2026}.
Each supported object is represented by one or more \osm{} nodes, ways, or relations. Coordinates and relation membership encode point, path, area, or composite geometry, while UAM-specific tags identify the object type and record its attributes. 
The current editor provides presets, map styles, a shared infrastructure icon, and structured attribute templates for the airspace elements and CNS infrastructure sites used in the present workflow. It also provides geometry smoothing, validation, scenario package export, visualization, and result-review functions. The toolchain deliberately follows a manual design route: users draw and edit each object against the base map, rather than generating the network through automated procedures such as map-driven corridor generation \cite{verma2022corridors} or obstacle-aware path optimization \cite{tang2021afps}. Manual editing keeps every design decision visible, adjustable, and explainable to practitioners; automated generators remain compatible extensions, since they would produce the same object representation. 
\subsection{Design Workflow}

\begin{figure*}[t]
  \centering
  \includegraphics[width=0.95\textwidth]{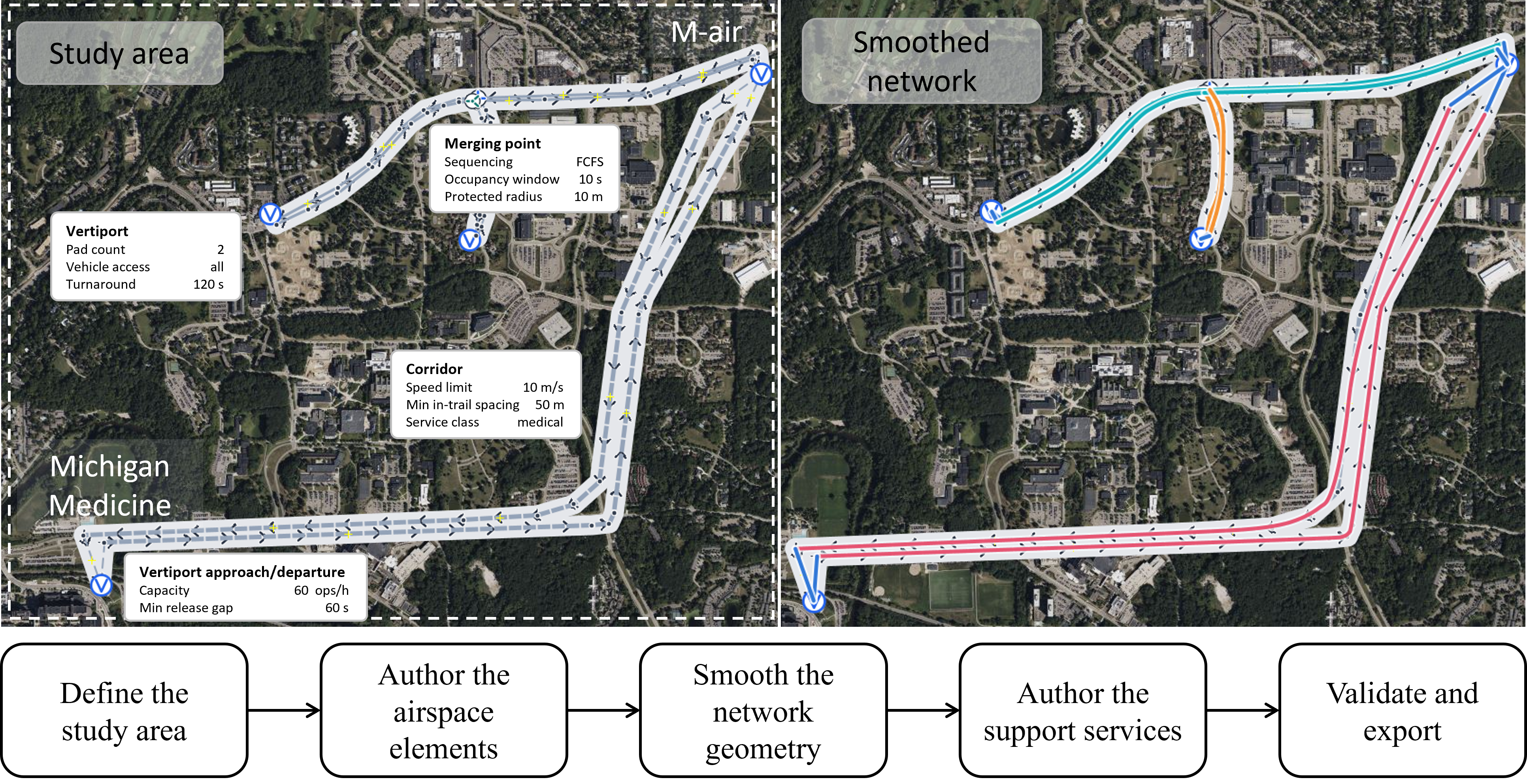}
  \caption{The currently implemented design path. Top left: map-based element creation and representative attributes. Top right: corridor-geometry smoothing. Bottom: the creation, smoothing, validation, and export sequence of the workflow.}
  \label{fig:editor-workflow}
\end{figure*}

Generalizing the implemented path in Fig.~\ref{fig:editor-workflow}, the design workflow comprises five stages:
\begin{itemize}
  \item \textit{Define the study context}: load the geographic base map and delineate the study area.
  \item \textit{Create the airspace elements}: draw each element's geometry, edit its attributes through the structured templates, and establish the connectivity among elements.
  \item \textit{Smooth the network geometry}: refine the piecewise-linear drafts of the drawn geometry---polyline centerlines and polygonal outlines---into smooth curves and shapes (Section~\ref{sec:geometry-smoothing}).
  \item \textit{Create the support services}: place CNS devices, contingency landing sites, and other service objects, and enter their service attributes.
  \item \textit{Validate and export}: run the representation and design diagnostics over both the airspace network and the support services, and package the specification for the simulator.
\end{itemize}
The resulting digital-network specification can be reused across controlled studies under different demand, environment, vehicle, and operating-policy settings.

\subsection{Geometry Smoothing}
\label{sec:geometry-smoothing}

Geometry smoothing addresses a consequence that manual creation inevitably brings: in \josm{}, the geometry of every airspace resource is drawn from discrete \osm{} nodes, so each element enters the editor in piecewise-linear form---a corridor centerline as a waypoint path, a cell or layer outline as a polygon. Smoothing refines these drafts into flyable shapes, rounding the joints between segments into curves. The upper panels of Fig.~\ref{fig:editor-workflow} illustrate this step for a corridor: the chosen method transforms the raw centerline into a smoothed form. \loft{} provides several default methods, including B-spline, Catmull--Rom, Hermite, Chaikin, and NURBS curves \cite{farin2002cagd}, and also allows users to supply their own smoothing rules. The exported network records the selected method and its object-specific parameters so that alternative rules can be compared across runs. 

\looseness=-1 The choice of smoothing method and parameters is an operational geometry problem: it changes path length, curvature, turn radius, buffer containment, and proximity to nearby resources. An aggressive smoother may overshoot sparse waypoints or leave the intended geofence, while a conservative smoother may keep corners too sharp for low-altitude vehicles. The toolchain identifies this trade-off and exposes it through the smoothing interface; resolving it for vehicle classes and airspace design constraints is left as an open design problem.

\subsection{Validation and Diagnostics}

A manually designed airspace network raises a question before simulation: how much of a design's operational risk can be identified from the design alone? Many hazards require no traffic to become visible---a corridor whose turn radius exceeds the maneuverability of its eligible vehicles, adjacent corridors spaced more closely than their protection buffers, capacity discontinuities that predetermine where queues will form, or declared service coverage that the placed infrastructure cannot deliver. Civil engineering answers the analogous question with design codes---e.g., the geometric design standards for highways \cite{aashto2018greenbook}---but structured airspace does not yet have one.

The final workflow stage prototypes such rule-based screening. Integrity checks first verify that the representation is well formed: complete attributes, valid references, and type-consistent geometry. Design diagnostics then flag latent risks of the kind above, evaluated against the intended operating concept; they are advisory, flagging concerns without blocking the workflow. Table~\ref{tab:validation-checks} organizes the checks into representative categories as a first structure for what such screening should cover. Some criteria can be informed by FAA/NASA concepts and future industry guidance \cite{faa2023,thipphavong2018}; the current implementation covers representation integrity and a subset of the design diagnostics, and it is not a certification system. Which criteria a design code for structured airspace should contain, and how far they can be checked digitally before any flight, remain open research questions.

\begin{table}[t]
  \centering
  \caption{Example representation and operational-design diagnostics}
  \label{tab:validation-checks}
  \footnotesize
  \setlength{\tabcolsep}{2.6pt}
  \renewcommand{\arraystretch}{1.12}
  \begin{tabular}{@{}l>{\raggedright\arraybackslash}p{0.72\columnwidth}@{}}
    \toprule
    Category & Example diagnostic items \\
    \midrule
    Object integrity & Stable identity and type; required attributes; valid references; type--geometry compatibility \\
    Maneuverability & Turn radius vs.\ vehicle limits; corridor-join continuity; buffer containment \\
    Separation \& safety & Corridor spacing or overlap; altitude-layer interaction; protected-region adequacy \\
    Operational consistency & Speed--spacing--capacity consistency; eligibility, access, and priority conflicts \\
    Flow \& network structure & Capacity discontinuities along feasible paths; likely bottlenecks; missing alternatives \\
    Infrastructure \& services & Device/model completeness; coverage gaps vs.\ declared requirements; status and redundancy~assumptions \\
    Contingency resources & Site availability, capacity, and eligibility; access or reachability assumptions; missing~alternates \\
    \bottomrule
  \end{tabular}
\end{table}

\section{Fast-Time Simulation Core}
\label{sec:implementation}
\label{sec:vehicle-environment}

\begin{figure}[t]
  \centering
  \includegraphics[width=\columnwidth]{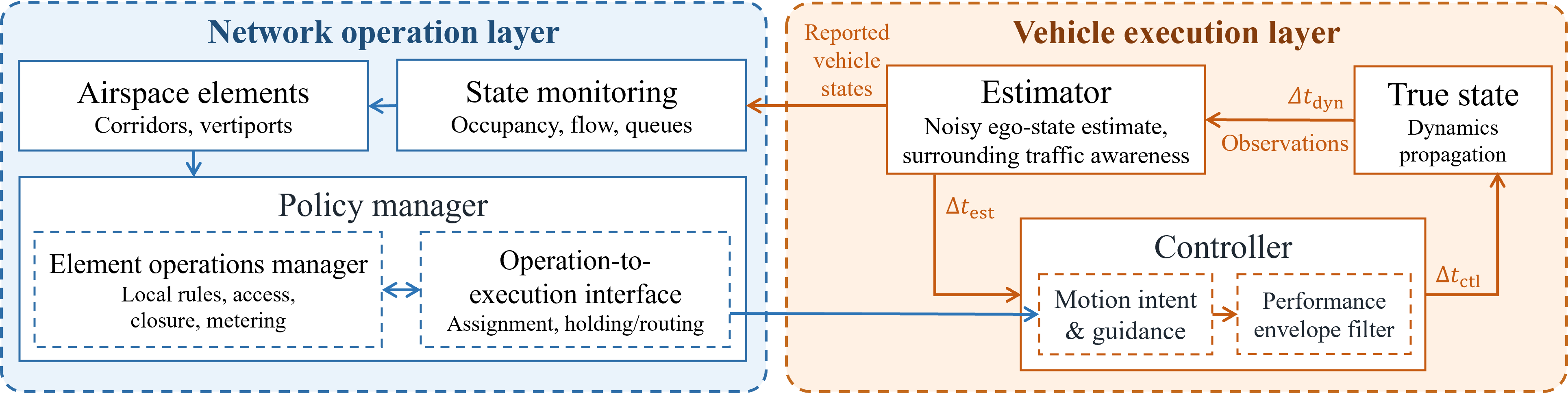}
  \caption{Internal architecture of the \loft{} fast-time simulation core.}
  \label{fig:simulation-core}
\end{figure}

\looseness=-1 With the scenario inputs of Section~\ref{sec:overview} in place, the fast-time simulation core executes the coupled network- and vehicle-level processes in the middle box of Fig.~\ref{fig:overall-framework}. Fig.~\ref{fig:simulation-core} expands that block. Its left half contains the network operation layer, its right half contains the vehicle execution layer, and the arrows show the closed loop that binds management decisions to realized motion and returns vehicle behavior to network monitoring.

The two layers advance in a coordinated fast-time loop that follows Fig.~\ref{fig:simulation-core} clockwise. Each cycle starts at the state-monitoring module, which aggregates the latest reported vehicle states into element-level operating conditions such as occupancy, flow, and queues. The airspace elements carry these monitored states together with their attributes, and the policy manager acts on this monitored network and the pending flight requests: its element operations manager updates each element's local rules, access, closure, and metering state, while its operation-to-execution interface turns these decisions into per-flight operational inputs---assignments, holding, and routing. These inputs enter each vehicle's own execution loop: the controller converts the current assignment and local operating rules into commands, the commands propagate the vehicle's true state through the dynamics, and the estimator recovers a state estimate from noisy observations of that true state. The vehicle loop runs at its configured module intervals (\(\Delta t_{\mathrm{ctl}}\), \(\Delta t_{\mathrm{dyn}}\), \(\Delta t_{\mathrm{est}}\) in Fig.~\ref{fig:simulation-core}), typically completing several vehicle updates per policy cycle, before the estimated states are reported back to state monitoring---closing the loop. Element and vehicle histories are recorded throughout for the evaluation outputs of Section~\ref{sec:overview}. The following subsections detail the two sides of this loop.

\subsection{Network Operation Layer}

The network operation layer in \loft{} treats each airspace element as a managed operational resource. Let \(\mathcal{E}\) denote the subset of operational objects that serve as managed airspace elements. Following the left half of Fig.~\ref{fig:simulation-core}, the layer operates as a chain: the state-monitoring module aggregates reported vehicle states into element-level operating conditions; the airspace elements carry these monitored states together with their operational attributes; and the policy manager acts on the monitored network, maintaining each element's operating state and issuing per-flight operational inputs to the vehicle execution layer.

At each simulation time \(t\), the network operation layer maintains a collection of monitored element states,
\begin{equation}
\mathbf{s}_{\mathcal{E}}(t)=\{\mathbf{s}_e(t):e\in\mathcal{E}\},
\end{equation}
where \(\mathbf{s}_e(t)\) is the state record associated with airspace element \(e\). In the implementation, these records are obtained by looking up the flights currently assigned to, occupying, or approaching each element and aggregating their reported states together with element status fields. 
Typical monitored states include occupancy, vehicle count, queue length, reservations, entry and exit flow, average speed, delay, capacity usage, availability, and closure status.

The monitored-state collection forms the direct interface to the operating-policy modules. At each time \(t\), the policy modules map the shared scenario information to operational policy decisions,
\begin{equation}
\mathbf{a}(t)=\big(\mathbf{a}^{\mathrm{str}}(t),\mathbf{a}^{\mathrm{tac}}(t),\mathbf{a}^{\mathrm{con}}(t)\big)
=\pi\big(\mathcal{N},\mathbf{s}_{\mathcal{E}}(t),\mathcal{D}(t),\Xi(t)\big),
\end{equation}
where \(\pi\) denotes the combined mapping of the policy modules in \(\Pi\); \(\mathcal{N}\) is the portion of the digital network exposed through the selected simulator adapter; \(\mathcal{D}(t)\) is the demand information available at time \(t\), such as released requests, active flights, and queued requests; \(\Xi(t)\) denotes the exogenous operating conditions available at that time; and \(\mathbf{a}^{\mathrm{str}}(t)\), \(\mathbf{a}^{\mathrm{tac}}(t)\), and \(\mathbf{a}^{\mathrm{con}}(t)\) are the strategic, tactical, and contingency decisions. The present runtime adapter primarily exposes the managed airspace elements; direct policy access to additional operational-object families is part of the extensible interface.
These decisions can include demand-capacity balancing, flow management, route selection, spacing-rule adjustment, reassignment and rerouting, element closure, and ground holds.

The two components inside the policy manager in Fig.~\ref{fig:simulation-core} convert these policy decisions into concrete decisions for the two sides of the simulation. On the airspace-element side, the element operations manager maintains each element's active local rules, access status, closure, and metering state. On the vehicle side, the operation-to-execution interface translates the decisions into per-flight operational inputs---each flight's assignment, active element, access decision, and holding or routing instruction---denoted \(\mathbf{a}^{\mathrm{op}}_i(t)\) in Section~\ref{sec:vehicle-execution-loop}.

\subsection{Vehicle Execution Layer}
\label{sec:vehicle-execution-loop}

The vehicle execution layer determines how the per-flight operational inputs issued by the network operation layer are realized as vehicle motion in fast time.
As shown in the right half of Fig.~\ref{fig:simulation-core}, three core modules close this loop for each vehicle. The \emph{Estimator} maintains a noisy ego-state estimate and surrounding-traffic awareness from the observations available under the current support conditions, supplies those estimates to the controller, and reports the vehicle state to the network operation layer. The \emph{Controller} converts the per-flight operational input and the local operating rules of the active element into motion intent and guidance, then filters the resulting command through the vehicle's performance envelope using the estimated state and local environment and support conditions. The \emph{True state} module propagates the filtered command through the vehicle dynamics and returns observations for the next estimation update. This estimator--controller--dynamics loop may use distinct update intervals \(\Delta t_{\mathrm{est}}\), \(\Delta t_{\mathrm{ctl}}\), and \(\Delta t_{\mathrm{dyn}}\), as indicated in the figure.

At global simulation time \(t\), let \(r_i(t)\in\mathcal{E}\) be the active airspace element for flight \(i\), let \(\mathbf{a}^{\mathrm{op}}_i(t)\) be the per-flight operational input received through the operation-to-execution interface, let \(\xi_i(t)\) be the local operating-condition sample at the vehicle's current position, combining exogenous environmental conditions with any support effects supplied by relevant operational-object interpreters, and let \(\zeta_i\) denote the vehicle type. 
The three modules can then be formulated with module-specific update intervals as
\begin{equation}
\begin{aligned}
&\big(\hat{\mathbf{x}}^{\mathrm{ego}}_i(t),
\widehat{\mathcal{X}}^{\mathrm{nbr}}_i(t),
\mathbf{b}^{\mathrm{est}}_i(t)\big)\\
&\quad=
\mathcal{H}^{\mathrm{est}}_{\zeta_i}\big(
\mathbf{b}^{\mathrm{est}}_i(t-\Delta t_{\mathrm{est}}),
\mathcal{Y}_i(t),
\xi_i(t),
\Delta t_{\mathrm{est}}
\big),\\
&u^{\mathrm{ref}}_i(t)
=
\mathcal{C}_{\zeta_i}\big(
r_i(t),
\mathbf{a}^{\mathrm{op}}_i(t),
\hat{\mathbf{x}}^{\mathrm{ego}}_i(t),
\widehat{\mathcal{X}}^{\mathrm{nbr}}_i(t),
\xi_i(t),
\Delta t_{\mathrm{ctl}}
\big),\\
&\mathbf{x}^{\mathrm{true}}_i(t+\Delta t_{\mathrm{dyn}})
=
\mathcal{F}_{\zeta_i}\big(
\mathbf{x}^{\mathrm{true}}_i(t),
u^{\mathrm{ref}}_i(t),
\xi_i(t),
\Delta t_{\mathrm{dyn}}
\big).
\end{aligned}
\end{equation}
Here \(\mathcal{H}^{\mathrm{est}}_{\zeta_i}\), \(\mathcal{C}_{\zeta_i}\), and \(\mathcal{F}_{\zeta_i}\) are the update functions of the estimator, controller, and true-state modules introduced above; \(\mathcal{Y}_i(t)\) collects the measurements or tracks available to vehicle \(i\) from onboard navigation, onboard sensing, communication support, and surveillance support; and \(\mathbf{b}^{\mathrm{est}}_i(t)\) is the estimator's internal state. The three modules may use different update intervals \(\Delta t_{\mathrm{est}}\), \(\Delta t_{\mathrm{ctl}}\), and \(\Delta t_{\mathrm{dyn}}\).

\section{Case Study: Trajectory-Based versus Aggregate-Based Operation}
\label{sec:ops-mode-study}

This case study compares trajectory-based operation management with the aggregate-based alternative to characterize their different operational behaviors. Because aggregate-based management remains an emerging concept of operations, we ask two questions in particular: whether it can relieve the scalability burden of per-flight trajectory coordination, and how its safety performance compares with that of trajectory-based management.
The case study consists of two experiments. The first investigates the safety--efficiency trade-off of each policy; the second fixes one common operating point on the resulting trade-off curves and compares the policies across the full set of evaluation dimensions.

The scenario airspace network, shown in the editor view of Fig.~\ref{fig:editor-workflow}, was constructed with the map-based toolchain of Section~\ref{sec:toolchain}, using the local road network around U-M's North and Medical Center campuses in Ann Arbor as a geographic scaffold. It comprises four vertiports connected by corridors, with one controlled crossing and vertiport approach and departure paths. Two modeled vertiports are placed near the Mcity Test Facility---the Ann Arbor endpoint of U-M's M-Air research corridor---and near a Michigan Medicine site; U-M has stated that M-Air is intended to support Michigan Medicine's Survival Flight and possible future transport of organs and medicines \cite{mair2025corridor}. This real-world initiative provides only geographic and application context for the case study: the modeled vertiport locations, pad counts and service times, corridor connections, demand, and operating parameters are assumed and do not represent an implemented or approved deployment.

Demand is a homogeneous Poisson stream per origin--destination pair, uniform across the six routable ordered vertiport pairs, at a total level of 280 requests/h---a relatively high demand for this network, chosen so that traffic pressure is substantial while the network is not fully saturated.
Both experiments run over a fixed one-hour horizon (\(T=3{,}600\)~s), with requests arriving throughout.
All policies share the same vehicle model, corridor-following controller, local operating rules, and traffic-awareness assumptions. The network configuration and parameter settings of the study are summarized in Table~\ref{tab:ops-parameters}; all values are assumed scenario settings rather than calibrated parameters or validated capacities from an operational deployment.

\subsection{Compared Policy Implementations}
\label{sec:ops-strategies}

We compare four policy implementations, two per management concept. For trajectory-based management, \textit{4-D reservation} resolves all contention before departure by booking time windows on every shared resource along a flight's route; it is evaluated with a first-come, first-served (FCFS) booking rule and with an optimized booking order. For aggregate-based management, \textit{demand-capacity balancing (DCB) metering} limits only the rate at which flights enter each airspace element and performs no flight-level deconfliction; it is evaluated with an FCFS release rule and with a heuristic release that spreads clustered departures apart. Figures and tables use the compact labels \textit{4-D FCFS}, \textit{4-D Opt.}, \textit{DCB FCFS}, and \textit{DCB Heur.}, respectively.

\looseness=-1 For the FCFS policies, ``first come'' is defined by nondecreasing desired-departure time: requests are presented one at a time, each decision is committed immediately, and later requests cannot preempt or reorder earlier commitments. The heuristic policy processes requests in the same sequential order; only the optimized 4-D policy receives the full request set before the operating hour and may search its processing order. Throughout, a request \(f\) with desired departure \(\tau^{\mathrm{des}}_f\) follows a route through an element sequence \((e_1,\dots,e_{k_f})\) with along-route entry offsets \(o_i\), so a departure at \(\tau\) enters element \(e_i\) at \(t_i=\tau+o_i\). Every policy may delay a departure on the ground by at most the maximum ground hold \(H\), and rejects the request otherwise.

\subsubsection{4-D volume reservation (trajectory-based)}
Under 4-D volume reservation, all potential conflicts and contentions along a flight's route are resolved before departure by booking the protected time windows on shared resources. A candidate departure time \(\tau\) books the window
\begin{equation}
V_i(\tau)=\bigl[t_i-\tfrac{w_i}{2},\ t_i+\tfrac{w_i}{2}\bigr)
\label{eq:ops-window}
\end{equation}
around its entry time \(t_i=\tau+o_i\) at every resource along the route where flights contend for shared access---in this network, each corridor (metered at its entry), each crossing or merging point, and the vertiport pads at both ends---and \(\tau\) is \emph{feasible} when, on every resource, the booked windows never exceed that resource's concurrency limit \(c_i\) at any instant (\(c_i=1\) except at vertiports, where it is the pad count). A \emph{reservation buffer} \(\beta\) sets the protected duration \(w_i\). At a crossing or merging point, \(w_i=\beta\), so two flights cannot occupy the point within the buffer of each other. For a corridor, the in-trail following constraint extends the buffer to \(w_i=\max(\beta,\,s^{\min}_i/v_i)\), where \(s^{\min}_i\) is the corridor's minimum in-trail spacing and \(v_i\) its planned speed. 
At a vertiport, one \emph{movement}---a departure or an arrival---occupies a pad for a \emph{service time} \(d_i\), the modeled time to clear the approach or departure path (climb-rate-limited on these steep segments), so the window stretches to cover the whole service time plus the buffer, \(V_i(\tau)=[t_i-\tfrac{\beta}{2},\ t_i+d_i+\tfrac{\beta}{2})\). Together with the pad-count concurrency limit, this is equivalent to requiring that some pad remain free for the entire interval.
\begin{enumerate}
  \item \textit{4-D reservation (FCFS)} processes requests sequentially in desired-departure order. For each request, it assigns the earliest feasible departure and immediately commits the corresponding reservations:
  \begin{equation}
  \tau_f=\min\bigl\{\tau\geq\tau^{\mathrm{des}}_f \;:\; \tau\ \text{is feasible}\bigr\}.
  \label{eq:ops-fcfs}
  \end{equation}
  \item \textit{4-D reservation (optimized booking)} searches the commitment order \(\pi\) over the full request set \(\mathcal{A}\)---because feasibility is checked against previously committed reservations, the commitment order changes the resulting departures:
  \begin{equation}
  \pi^{\star}=\underset{\pi\in\Pi(\mathcal{A})}{\mathrm{argmin}}\;
  \Bigl(R(\pi),\ \sum_{f\in\mathcal{A}}\bigl(\tau_f(\pi)-\tau^{\mathrm{des}}_f\bigr)\Bigr),
  \label{eq:ops-obj}
  \end{equation}
  where \(\tau_f(\pi)\) is the departure that rule~\eqref{eq:ops-fcfs} assigns to request \(f\) when the requests are committed in the order \(\pi\), and \(R(\pi)\) is the resulting rejection count. The objective is lexicographic---the rejection count first, the total ground hold second---and the search is a seeded local search over \(\pi\) with the parameters of Table~\ref{tab:ops-parameters}.
\end{enumerate}

\subsubsection{Demand-capacity balancing (aggregate-based)}
DCB performs no flight-level deconfliction. Its native parameter is a capacity: each element \(e\) accepts at most \(C_e\) entries per hour, enforced as an integer quota \(q_e\) within a rolling window \(W_e\) (with \(q_e/W_e=C_e/3600\)). The window is rolling: no interval of length \(W_e\), wherever it starts, may contain more than \(q_e\) entries. Writing \(n_e(t)\) for the largest number of committed entries in any such interval that would also contain a new entry at \(t\), and recalling that a release at \(\tau\) enters the \(i\)-th route element \(e_i\) at time \(\tau+o_i\), a request is released at the earliest time at which every element on its route still has quota available:
\begin{equation}
\tau_f=\min\Bigl\{\tau\geq\tau^{\mathrm{des}}_f \;:\; n_{e_i}(\tau+o_i)<q_{e_i}\ \ \forall i\Bigr\}.
\label{eq:ops-dcb}
\end{equation}
Under the nominal scenario evaluated here, the DCB implementation leaves post-release contention to the vehicle execution layer; more general DCB policies may still reroute or otherwise manage airborne flights in response to capacity changes or disruptions. A capacity \(C\) and a reservation buffer \(\beta\) describe the same entry rate at two scales: the 4-D buffer keeps every pair of consecutive entries at least \(\beta\) seconds apart, whereas a capacity of \(C=3600/\beta\) entries per hour admits the same rate on average without constraining individual pairs. Every DCB capacity setting therefore has a natural 4-D buffer counterpart \(\beta=3600/C\). 
\begin{enumerate}
  \item \textit{DCB metering (FCFS)} processes requests sequentially in desired-departure order, releasing each by rule~\eqref{eq:ops-dcb} and committing its entries along the route.
  \item \textit{DCB metering (heuristic release with flow spreading)} processes the same sequential request stream under rule~\eqref{eq:ops-dcb} and adds one bounded spreading step to each release. The motivation is that a quota alone permits up to \(q_e\) flights to enter an element at nearly the same instant---legal under the capacity, but such a cluster must then resolve its spacing in the air, a case that the quota alone handles poorly. The heuristic remedy is to spread the flow: hold each clustered release briefly, until its entries approach the uniform spacing that the quota already implies---one entry per \(W_e/q_e\) seconds on an element whose rolling window \(W_e\) admits \(q_e\) entries. With \(m(\tau)\) denoting the worst entry gap along the route at a candidate release time \(\tau\), measured in units of this uniform-flow headway, the request is released at the earliest quota-feasible time in \([\tau^{0}_f,\ \tau^{0}_f+\Delta]\) whose margin reaches \(m(\tau)\geq 1\), where \(\tau^{0}_f\) is the earliest quota-feasible release of rule~\eqref{eq:ops-dcb}; a request in light traffic thus departs at \(\tau^{0}_f\) with zero added delay, and when no time within the tolerance \(\Delta\) reaches full margin, the release takes the largest-margin time instead. Each request's subproblem is solved exactly---\(m\) is piecewise linear in \(\tau\)---but the rule as a whole remains a greedy heuristic: sequential, committed request by request, with no claim of global optimality. The served volume is unchanged, and the quota remains the only hard constraint---no flight-level reservation is created.
\end{enumerate}

\begin{table}[t]
  \centering
  \caption{Assumed scenario parameters shared across the experiments.}
  \label{tab:ops-parameters}
  \footnotesize
  \setlength{\tabcolsep}{3pt}
  \renewcommand{\arraystretch}{1.08}
  \begin{tabular}{@{}l>{\raggedright\arraybackslash}p{0.62\columnwidth}@{}}
    \toprule
    Parameter & Setting \\
    \midrule
    \multicolumn{2}{@{}l}{\textit{Terminal service settings}} \\
    Pad service time \(d_i\) & M-Air-side vertiport 41.7 s (3 pads); Michigan-Medicine-side 60.0 s (6 pads); two auxiliaries 23.4 s (3 pads each) \\
    \midrule
    \multicolumn{2}{@{}l}{\textit{Conflict-point buffer size (value set per experiment)}} \\
    ~~4-D: reservation buffer & \(\beta\) [s] \\
    ~~DCB: capacity & \(C=3600/\beta\) [entries/h] for corridors and crossings \\
    \midrule
    \multicolumn{2}{@{}l}{\textit{Strategic policies}} \\
    Maximum ground hold \(H\) & 900 s \\
    Policy information & 4-D Opt.: full request set; all others: sequential requests only \\
    Optimized booking search & seeded local search, 150 iterations, patience 50 \\
    DCB rolling window \(W_e\) & \(\approx\)300 s (quota-exact per element) \\
    DCB release search step & 1 s \\
    DCB flow spreading & target \(W_e/q_e\); tolerance \(\Delta=60\) s \\
    \midrule
    \multicolumn{2}{@{}l}{\textit{Execution layer (fixed across all policies) and metrics}} \\
    Crossing control & FCFS: one vehicle at a time in the 40 m protected zone; arrivals hold at the zone perimeter in arrival order \\
    Queue-spacing setpoint & 50 m \\
    Nominal in-trail spacing target & 90 m \\
    Queue-pair classification & both vehicles \(<\) 5 m/s \\
    Reference separation \(d_{\mathrm{ref}}\) & 10 m \\
    Reference deceleration \(a_{\mathrm{ref}}\) & 3 m/s\(^2\) \\
    \bottomrule
  \end{tabular}
\end{table}

The two concepts thus restrict the same nominal entry rate in two different ways: a reservation forbids any two entries closer than the buffer, whereas a quota only counts entries within a window, so several flights may enter close together as long as the count holds. Architecturally, the 4-D implementations use the pre-flight interfaces of the policy manager but not the state-monitoring feedback loop, while the DCB implementations rely on element-level entry counts and leave separation to the execution layer. Table~\ref{tab:ops-parameters} summarizes the scenario settings shared by all four policies.

\subsection{Experiment 1: Safety--Efficiency Trade Space}
\label{sec:ops-exp1}

\subsubsection{Scenario settings}
The first experiment maps how each policy trades efficiency against spacing margin as access to the network's conflict points is progressively restricted. Exploiting the buffer--capacity correspondence of Section~\ref{sec:ops-strategies}, all conflict-point settings are driven by the single buffer size \(\beta\): the 4-D reservation buffer is set to \(\beta\), and the DCB corridor and crossing capacities to the matched rate \(C=3600/\beta\), so at every setting the two concepts impose the same nominal entry rate and differ only in how they enforce it. We vary \(\beta\) over \(\{10,15,20,30,35,40,45,60\}\) s (\(C\) from 360 down to 60 entries/h), with ten paired replications per setting. Each setting yields one point per policy in the delay--margin plane: total delay per generated request against the fifth-percentile along-track gap.

\subsubsection{Evaluation metrics}
The efficiency axis is the total delay per generated request at the cutoff: for each request, the ground hold accrued from its desired departure to its actual departure (or to \(T\) if still held), plus the airborne delay of its flight so far---elapsed airborne time minus the nominal unimpeded time to its current route progress. 
The safety axis is the fifth-percentile along-track gap---the spacing that 95\% of observed gaps exceed, a robust statistic of a run's most crowded moments. 

\subsubsection{Results}

\begin{figure}[t]
  \centering
  \includegraphics[width=0.6\columnwidth]{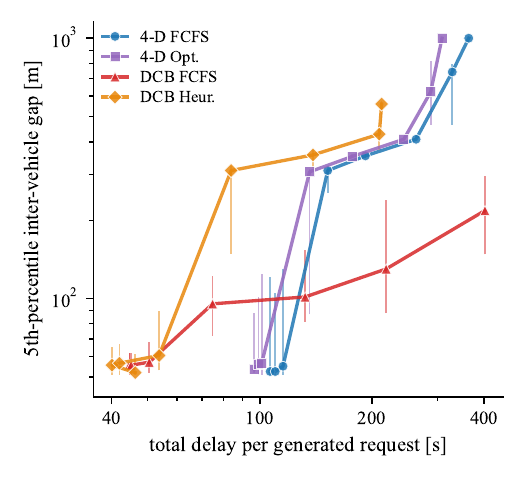}
  \caption{Safety--efficiency trade space of the four policy implementations. The vertical axis is the fifth-percentile inter-vehicle gap, the spacing that 95\% of observed vehicle gaps exceed; larger is safer.}
  \label{fig:ops-tradespace}
\end{figure}

Fig.~\ref{fig:ops-tradespace} shows the resulting trade space; up and to the left is better---more spacing margin for less delay. Because the buffer size is shared, the four curves are directly comparable point by point: the \(k\)-th marker of every curve carries the same \(\beta\). Each marker is the median of the run-level statistic over the ten paired replications, and each whisker spans the bootstrap 95\% confidence interval of that median (obtained by resampling the replications with replacement and recomputing the median). 
Between-policy differences here and in Experiment 2 are assessed on paired differences, evaluating both policies on the same replication.

At tight buffers (\(\beta=10\)--20 s), the four policies deliver nearly the same spacing margin---fifth-percentile gaps of 52--56 m---at very different delays: the two DCB curves essentially coincide at 40--46 s per request, while 4-D Opt.\ needs 97--101 s and 4-D FCFS 107--115 s. The low-delay region below \(\approx\)50 s per request is reached only by the aggregate-based family.

As the buffer widens (\(\beta=35\)--60 s), the ranking changes. The two 4-D curves convert the added delay into margin almost directly, because reservations space flights out before departure: their gaps grow to the 1 km recording cap while their delays roughly triple over the sweep, with 4-D Opt.\ ahead of 4-D FCFS throughout. DCB Heur.\ remains the most favorable, reaching 310--559 m of margin for only 84--212 s of delay. DCB FCFS becomes the least favorable: tightening its capacities raises the gap only to 96--218 m while its delay grows to 75--402 s.

The wide-buffer weakness of DCB FCFS stems from demand clustering: at \(\beta=60\) s, 386 of its 402 s of delay is ground waiting for quota to free up, but when the entries blocking the rolling window are themselves clustered, they age out of the window together, so the held flights become quota-feasible almost at once and the FCFS rule releases them together---the arrival burst echoes into a release burst, one window later. The flights then enter the network nearly together---the protected zone of the crossing, operated for one vehicle at a time (Table~\ref{tab:ops-parameters}), holds more than one vehicle in 2.5 episodes per run---and the long wait yields only a 218 m gap where 4-D FCFS reaches the 1 km cap at comparable delay. The heuristic flow spreading method removes exactly this failure: the same admitted flow, spread to the uniform-flow spacing, turns the identical capacity into a 559 m gap for 212 s of delay. 

Overall, the DCB Heur.\ frontier is the most favorable in the sweep---upper-left of every other curve---and the worst-seed minimum gap never leaves 50.0 m, the queue spacing commanded by the execution layer, so the policies trade margin above this floor rather than producing close encounters below it. The widest settings mark the over-protective end (a fifth-percentile gap beyond 1 km on corridors a few kilometers long corresponds to nearly empty airspace), so the operationally relevant region lies at \(\beta\lesssim 45\) s; within it, \(\beta=20\) s sits at the knee of all four delay curves---delay is nearly flat between \(\beta=10\) and 20 s but rises steeply beyond---and is adopted as the common operating point for the second experiment.

\subsection{Experiment 2: Detailed Comparison at a Shared Operating Point}
\label{sec:ops-exp2}

\subsubsection{Scenario settings}
Experiment 1 established how the policies trade safety against efficiency; this second, complementary experiment characterizes them more fully. At the common operating point selected in Experiment 1 (\(\beta=20\) s, i.e., \(C=180\) entries/h), it evaluates the four implementations across the simulator's evaluation dimensions---efficiency, safety, and external impact---and adds computation metrics to assess the scalability of each implementation. The evaluation uses forty paired replications. Computation timings are measured on one machine (AMD Ryzen 9 9950X, 128 GB, Python 3.13).

\subsubsection{Evaluation metrics}
Table~\ref{tab:ops-mode-280} reports one compact metric group per evaluation dimension. Efficiency covers the completion ratio (the fraction of generated requests completed by the cutoff \(T\)), the per-request delay of Experiment 1 split into its ground and airborne components, and the mean flight time over flights completed by \(T\). Among the safety metrics, gaps are along-track center-to-center distances between same-corridor vehicle pairs: the 5th-percentile gap carries over from Experiment 1; below-90 m exposure accumulates the time pairs spend closer than the 90 m in-trail spacing target, normalized per cruise flight-hour; the peak crossing queue is the largest number of vehicles simultaneously held at the crossing's stop line (Table~\ref{tab:ops-parameters}); a loss of separation is any pair closer than the reference separation \(d_{\mathrm{ref}}=10\) m; a geofence violation is any vehicle leaving its corridor containment; and the peak DRR grades each run's most demanding encounter by its braking demand relative to the reference deceleration \(a_{\mathrm{ref}}\), following the deceleration-rate-to-avoid-a-crash construction of surrogate-safety practice \cite{gettman2003,fazekas2017}, so values above one mean the encounter demanded more braking than the reference. Computation is the strategic computation time per request---the CPU time spent inside the strategic policy, excluding vehicle execution and simulator overhead. As external impact, propulsion energy per flight is reported from the uncalibrated vehicle energy model to demonstrate the dimension rather than to support operational conclusions.

\subsubsection{Results}

\begin{table}[t]
  \centering
  \caption{Evaluation at the common operating point.}
  \label{tab:ops-mode-280}
  \footnotesize
  \setlength{\tabcolsep}{2.0pt}
  \renewcommand{\arraystretch}{1.10}
  \begin{tabular}{@{}lcccc@{}}
    \toprule
    Metric & 4-D FCFS & 4-D Opt. & DCB FCFS & DCB Heur. \\
    \midrule
    \multicolumn{5}{@{}l}{\textit{Efficiency}} \\
    Completion ratio & 0.905 & 0.907 & 0.931 & 0.932 \\
    Ground delay [s/request] & 76.2 & 67.5 & 2.3 & 6.8 \\
    Airborne delay [s/request] & 27.1 & 27.6 & 42.3 & 37.2 \\
    Total delay [s/request] & 107.9 & 99.9 & 45.1 & 43.7 \\
    Mean flight time [s] & 216.5 & 216.4 & 231.3 & 225.0 \\
    \midrule
    \multicolumn{5}{@{}l}{\textit{Safety}} \\
    5th-percentile gap [m] & 59 & 58 & 54 & 55 \\
    Below-90 m exposure [s/flight-h] & 166 & 218 & 327 & 313 \\
    Peak DRR [--] & 1.43 & 1.40 & 1.60 & 1.59 \\
    Peak crossing queue [vehicles] & 1.0 & 1.0 & 3.0 & 2.0 \\
    Replications with loss of separation & 0/40 & 0/40 & 0/40 & 0/40 \\
    Replications with geofence violations & 0/40 & 0/40 & 0/40 & 0/40 \\
    \midrule
    \multicolumn{5}{@{}l}{\textit{Computation}} \\
    Strategic computation time [ms/request] & 1.67 & 229.2 & 0.71 & 8.4 \\
    \midrule
    \multicolumn{5}{@{}l}{\textit{External impact}} \\
    Energy per flight [kWh] & 0.448 & 0.449 & 0.458 & 0.456 \\
    \bottomrule
  \end{tabular}
\end{table}

Table~\ref{tab:ops-mode-280} reports the evaluation; delays are accrued over all generated requests, while flight time and energy are computed over the flights completed by \(T\).
\looseness=-1 The overall result is that the four implementations show their strengths in different evaluation dimensions. On efficiency, the aggregate-based implementations lead: they complete about 2.5 percentage points more of the offered demand within the hour and accrue less than half the total delay per request (44--45 s against 100--108 s), replacing pre-departure ground holding almost entirely with airborne sequencing. On safety, the trajectory-based implementations lead: they spend one-third to one-half less of each cruise flight-hour below the 90 m spacing target, their most demanding encounters require less braking (lower peak DRR), and they hold shorter queues at the controlled crossing (a peak of one vehicle against two to three); within the aggregate-based family, flow spreading recovers part of this margin gap at the cost of a small bounded ground hold. Meanwhile, no loss of separation and no geofence violation occurs in any run, and the run-minimum gap equals the 50 m queue spacing commanded by the execution layer in every run of every implementation---the safety differences are margins above a maintained floor, not threshold events. 

\emph{Computation and scalability.} Computation separates the implementations most sharply. Optimized 4-D booking spends 229.2 ms of strategic computation time per request---two orders of magnitude above the FCFS rules (1.67 and 0.71 ms)---and its cost grows with traffic, because every booking searches over a commitment set that itself grows with traffic. The DCB spreading heuristic costs 8.4 ms per request: above the FCFS rules, since every release additionally solves the bounded spreading step, but more than an order of magnitude below optimized booking, because it runs no global search and its checks consult aggregate entry counts in a bounded window rather than every committed trajectory. The aggregate-based heuristic therefore pairs the most favorable safety--efficiency frontier of Experiment 1 with a computation cost that stays close to the FCFS rules.

\subsection{Key Findings}
\label{sec:ops-findings}

Across the two experiments, the case study characterizes the two families as follows.
\begin{itemize}
  \item \emph{Trajectory-based management (4-D reservation).} Its safety performance is consistently strong, because the mechanism translates the reservation buffer \(\beta\) directly into spacing assurance: every conflict is resolved before departure, and tightening \(\beta\) widens every margin with a built-in per-pair commitment. Its weakness is efficiency and scalability under dense, high-tempo demand. The FCFS variant computes cheaply but accumulates more than twice the delay of the aggregate family---operationally inefficient under the tested high-demand conditions. The optimized variant performs well on both safety and efficiency, 
  but its searching commitment orders under pairwise deconfliction constraints cost two orders of magnitude more computation per request, growing with traffic---hard to scale to dense operations.
  \item \emph{Aggregate-based management (DCB metering).} It performs no pre-departure pairwise deconfliction, so it lacks the strong pre-flight safety assurance of trajectory-based methods: tightening its capacity also widens margins, but only indirectly, by thinning the admitted flow, and the remaining conflict resolution rests on en-route, onboard collision avoidance. In exchange, it delivers the efficiency it is designed for, serving more of the demand at less than half the delay in both experiments. In our experiments, its safety performance degrades under demand clustering, where the quota admits bursts that enter the network with short spacing. Based on this observation, we introduced the flow-spreading heuristic, which kept computation near the FCFS rules while sustaining good safety and efficiency, tracing the most favorable safety--efficiency frontier in the trade space.
\end{itemize}
In summary, under the evaluated nominal conditions, the experiments show that trajectory-based operation provides robust safety assurance but faces scalability limits, and that aggregate-based operation delivers excellent efficiency and can help resolve the scalability issue; notably, with one simple heuristic, aggregate-based management shows strong potential for good safety performance.

This is a preliminary study: the evaluation covers nominal operations only, and all margins are reported as measured rather than as compliance with any separation minimum. The aim is not to propose a new aggregate-based operation concept, but to compare and evaluate the two families comprehensively within \loft{}'s end-to-end workflow.

\section{Conclusions}
\label{sec:conclusion}

This paper presented \loft{}, an open-source fast-time traffic simulator designed for aggregate-based UAM operations over structured airspace. The central idea is that repeated low-altitude operations require simulation objects beyond individual trajectories: shared airspace resources must be created, monitored, and managed while vehicles execute through them. \loft{} realizes this idea end to end---a digital airspace network of operational objects covering both airspace resources and support services, a map-based toolchain that makes the network practical to build and validate, and a two-layer simulation core that couples policy-managed airspace elements with vehicle-level execution---while remaining able to host trajectory-based policies for controlled comparison.

The case study applied this workflow to compare trajectory-based 4-D reservation with aggregate-based demand-capacity balancing on a corridor network over Ann Arbor. Two findings stand out. First, trajectory-based reservation provides robust safety assurance but faces scalability limits: its optimized variant costs two orders of magnitude more computation per request, growing with traffic. Second, aggregate-based management shows a path to scale: it served more of the demand with more than 50\% less total delay per request, and a simple, bounded flow-spreading heuristic traced the most favorable safety--efficiency frontier in the sweep while using about 1/27 of the strategic computation of optimized per-flight booking. Within a nominal scenario with margins reported as measured, these results indicate the potential of aggregate-based management to relieve the scalability burden of per-flight coordination while sustaining good safety performance.

\looseness=-1 Two future directions follow naturally. First, the simulator models should be calibrated against field data from real low-altitude operations. Second, the operating strategies deserve a more comprehensive evaluation---under non-nominal conditions such as degraded support and contingency response, across demand levels, and over alternative airspace designs---to characterize each strategy and explore its potential for achieving safety and efficiency while balancing computation cost. More broadly, \loft{} offers a common fast-time testbed on which airspace designs and operating policies can be created, simulated, and compared before concepts move to field testing.

\section*{Acknowledgments}
The authors used ChatGPT (OpenAI) and Claude (Anthropic) to polish the wording and grammar of
author-written text. All technical content and conclusions are the authors' own; the authors
reviewed and verified all edits and take full responsibility for the final text.

\printbibliography[title={REFERENCES}]

\end{document}